\documentclass[10pt,twocolumn,letterpaper]{article}
\usepackage{times}
\usepackage{xcolor,graphicx,amsmath,amssymb,booktabs}
\usepackage[numbers,sort&compress]{natbib}
\usepackage[font=small,labelsep=period]{caption}
\usepackage[hyphens]{url}
\usepackage{microtype}
\definecolor{linkblue}{rgb}{0.21,0.49,0.74}
\usepackage[pagebackref,breaklinks,colorlinks,allcolors=linkblue]{hyperref}

\makeatletter
\renewcommand{\@maketitle}{
  \newpage\null\vskip .375in
  \begin{center}
    {\Large\bfseries\@title\par}
    \vspace*{24pt}
    {\large\lineskip .5em
      \begin{tabular}[t]{c}\@author\end{tabular}\par}
  \end{center}
}
\renewenvironment{abstract}
  {\centerline{\large\bfseries Abstract}\vspace*{12pt}\noindent\itshape\ignorespaces}
  {\vspace*{12pt}}

\font\subheadingfont=ptmb at 11pt
\font\subsubheadingfont=ptmb at 10pt
\newcommand{\numberedheading}[2]{#1{\texorpdfstring{\hskip -1em.~}{}#2}}
\newcommand{\paperheading}[1]{\@ifstar{#1*}{\numberedheading{#1}}}
\renewcommand{\section}{\paperheading{\@startsection{section}{1}{\z@}
  {-10pt plus -2pt minus -2pt}{7pt}{\large\bfseries}}}
\renewcommand{\subsection}{\paperheading{\@startsection{subsection}{2}{\z@}
  {-8pt plus -2pt minus -2pt}{5pt}{\subheadingfont}}}
\renewcommand{\subsubsection}{\paperheading{\@startsection{subsubsection}{3}{\z@}
  {-6pt plus -2pt minus -2pt}{3pt}{\subsubheadingfont}}}
\makeatother

\newcommand{\papertitle}{EpiFine: Learning a Metric Relative Pose Regressor from Unlabeled Image Pairs with Epipolar-Guided Multi-Constraint Supervision}
\newcommand{\projecturl}{https://sgk-000.github.io/epifine/}
\title{\papertitle}
\author{Shigeki Kobayashi\textsuperscript{1},
  Toru Tamaki\textsuperscript{2},
  Naoya Chiba\textsuperscript{3},
  Kazuyuki Miyazawa\textsuperscript{1},
  Yusuke Uchida\textsuperscript{1}\\[0.5em]
  \small\textsuperscript{1}GO Drive Inc.\qquad
  \textsuperscript{2}Nagoya Institute of Technology\qquad
  \textsuperscript{3}The University of Osaka\\[3pt]
  \large\href{\projecturl}{\texttt{\projecturl}}}
\hypersetup{
  pdftitle={\papertitle},
  pdfauthor={Shigeki Kobayashi, Toru Tamaki, Naoya Chiba, Kazuyuki Miyazawa, Yusuke Uchida},
  pdflang={en}
}

\begin{document}
\maketitle
\begin{abstract}
Estimating relative camera pose from an image pair is a fundamental computer vision task. Practical applications such as robotics and augmented reality require metric scale, but many existing methods recover only up-to-scale translation. Metric relative pose regression methods offer fast inference, yet their accuracy remains limited and acquiring ground truth for training is costly. Predictions from pretrained models provide pseudo-labels for training on unlabeled image pairs, but these pseudo-labels are often noisy and directly fitting a pose regressor to them can degrade its accuracy. To train a fast pose regressor with noisy pseudo-labels, we propose a joint training objective that converts correspondence, depth, and pose predictions into robust learning signals. Epipolar geometry provides a unifying framework for combining constraints derived from pseudo-labels while accounting for uncertainty and geometric inconsistency. We introduce an uncertainty-aware epipolar segment constraint and a robust pose constraint alongside the epipolar constraint. Together, these complementary constraints enable robust metric relative pose regression by reducing the influence of noise in the pseudo-labels. On the Map-Free Dataset, our method achieves a favorable accuracy–speed trade-off. Trained on unlabeled image pairs, it outperforms most zero-shot baselines while achieving lower latency than all of them. Its accuracy also exceeds that of some methods trained with ground truth.
\end{abstract}

\begin{figure}[t]
  \centering
  \includegraphics[width=\linewidth]{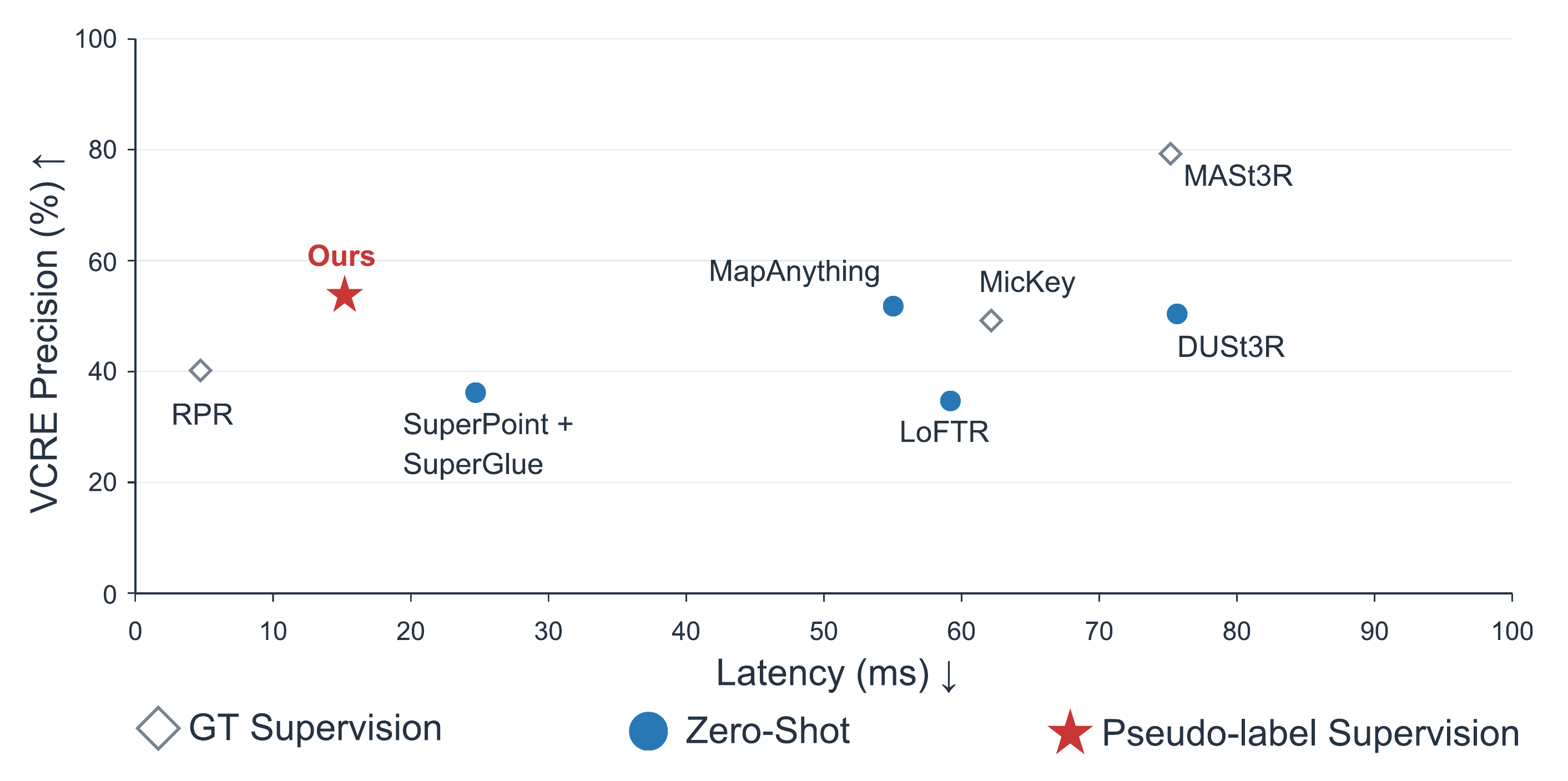}
  \caption{\textbf{Precision and inference time on Map-Free.}
The vertical axis shows VCRE Precision (higher is better), and the horizontal axis shows inference time (lower is better).
Markers distinguish training settings: GT supervision, zero-shot inference, and training on unlabeled image pairs using pseudo-labels.
Our method is faster and more accurate than most competing methods despite being trained only with pseudo-labels.}
  \label{fig:epifine-tradeoff}
\end{figure}

\section{Introduction}
\label{sec:intro}

Relative camera pose estimation~\cite{longuethiggins1981reconstructing} is a long-standing problem in computer vision.
A standard approach~\cite{multiview_geometry,nister2004fivepoint,hartley1997eightpoint} estimates the pose from point correspondences between two images.
Although correspondence-based methods~\cite{sift,superpoint,aliked,superglue,loftr,roma,loma} can handle large viewpoint changes~\cite{challenging_image_matching}, they recover translation only up to scale.
Without metric scale, these methods cannot determine the distance between the cameras, limiting their use in augmented reality and robotics.

Recovering \emph{metric relative pose} requires an additional source of scale information.
This information can be obtained using calibration patterns with known dimensions~\cite{xue2007calibration,cui2010calibration,zhang2000calibration,tsai1987calibration} or objects of known size~\cite{galvezlopez2016objectslam,frost2018scale,drummond2002tracking}.
However, these approaches require additional preparation.
Recent learning-based methods~\cite{mapfree,mickey} instead combine image correspondences with monocular metric depth predictions to recover metric relative pose.
However, these methods are computationally expensive at inference time because they require correspondence and depth estimation followed by geometric pose estimation.

Pose regression models~\cite{mapfree,loiseau2025alligat0r,balntas2018relocnet,en2018rpnet,rockwell2022eightpointvit,yin2024srpose} instead learn metric scale from ground-truth poses during training.
At inference time, they predict metric relative pose directly from an image pair, enabling efficient inference.
However, prior work~\cite{mapfree} identifies challenges in pose accuracy and reliable confidence estimation.
Confidence estimates are needed to reject unreliable pose predictions in practical applications.
Moreover, obtaining these ground-truth poses is costly.
For example, existing datasets use high-precision GPS/IMU measurements~\cite{kitti} or structure-from-motion (SfM) reconstruction with metric scale calibration~\cite{mapfree} to generate pose annotations.

Self-supervised methods~\cite{sfmlearner,monodepthv2,geonet,manydepth,prodepth} do not need ground-truth pose or depth; they use monocular videos to learn to estimate pose or depth by minimizing a photometric reconstruction loss.
These methods predict relative poses with an arbitrary but consistent scale; hence, they rely on known metric scale information, such as camera height~\cite{wagstaff2021scale} or velocity measurements~\cite{packnet_sfm,li2026sa4depth,gasperini2021r4dyn}, to resolve this scale ambiguity.
However, the photometric reconstruction loss is vulnerable to depth or pose errors that displace projected points far from their true correspondences, particularly under large viewpoint changes.
Because photometric gradients depend on pixel values around the projected points~\cite{sfmlearner}, they provide limited guidance for correcting these errors.

One way to reduce this dependence on local photometric gradients is to establish image correspondences and use epipolar and reprojection errors to supervise pose.
Following this approach, we use pretrained models to generate correspondences and metric depth, as well as relative poses, as pseudo-labels.
These pseudo-labels enable us to train the pose regressor on unlabeled image pairs.

However, a key challenge is the inaccuracy of these pseudo-labels; they often contain noise and outliers.
Therefore, using these pseudo-labels directly as training targets can propagate their noise to the pose regressor.

To address this challenge, we propose Epipolar-Guided Multi-Constraint Supervision, which unifies three constraints through epipolar geometry for metric relative pose regression.
These constraints address complementary aspects of pose learning: tolerating noise in the available predictions and reducing ambiguity in the estimated pose.
The Epipolar Constraint provides depth-independent geometric guidance but leaves metric pose underconstrained.
The Uncertainty-aware Epipolar Segment (UES) Constraint incorporates metric depth while allowing for its uncertainty, limiting the influence of depth prediction noise on pose learning.
The Robust Pose Constraint complements the UES Constraint by reducing the remaining pose ambiguity through direct supervision from geometrically filtered pseudo-poses.
Together, these constraints combine tolerance to uncertain depth predictions with direct pose supervision from geometrically filtered pseudo-poses.
The resulting objective reduces the influence of pseudo-label noise and enables robust metric relative pose learning from unlabeled image pairs.

We evaluate our method on the Map-Free Dataset~\cite{mapfree} and the KITTI Odometry Dataset~\cite{kitti}.
On Map-Free, our method achieves a favorable accuracy--speed trade-off (Figure~\ref{fig:epifine-tradeoff}).
Trained on unlabeled image pairs, it outperforms most zero-shot baselines while running at 15.2\,ms per image pair, faster than all of them.
It also achieves higher accuracy than some methods trained with ground truth.
On KITTI, where camera motion between frames is relatively small, we compare the visual odometry performance of our method and self-supervised depth and pose methods under the same inference settings to focus on differences in training methods.
Under these conditions, our method achieves lower translation and trajectory errors than the compared methods in both metric and scale-aligned evaluations.

Our contributions are as follows.
(1) We propose Epipolar-Guided Multi-Constraint Supervision, which enables robust metric relative pose learning from unlabeled image pairs by combining complementary constraints from correspondence, depth, and pose pseudo-labels.
These constraints limit the influence of pseudo-label noise.

(2) We introduce the UES Constraint, which defines a reprojection error that accounts for depth uncertainty.

\begin{figure*}[t]
  \centering
  \includegraphics[width=\linewidth]{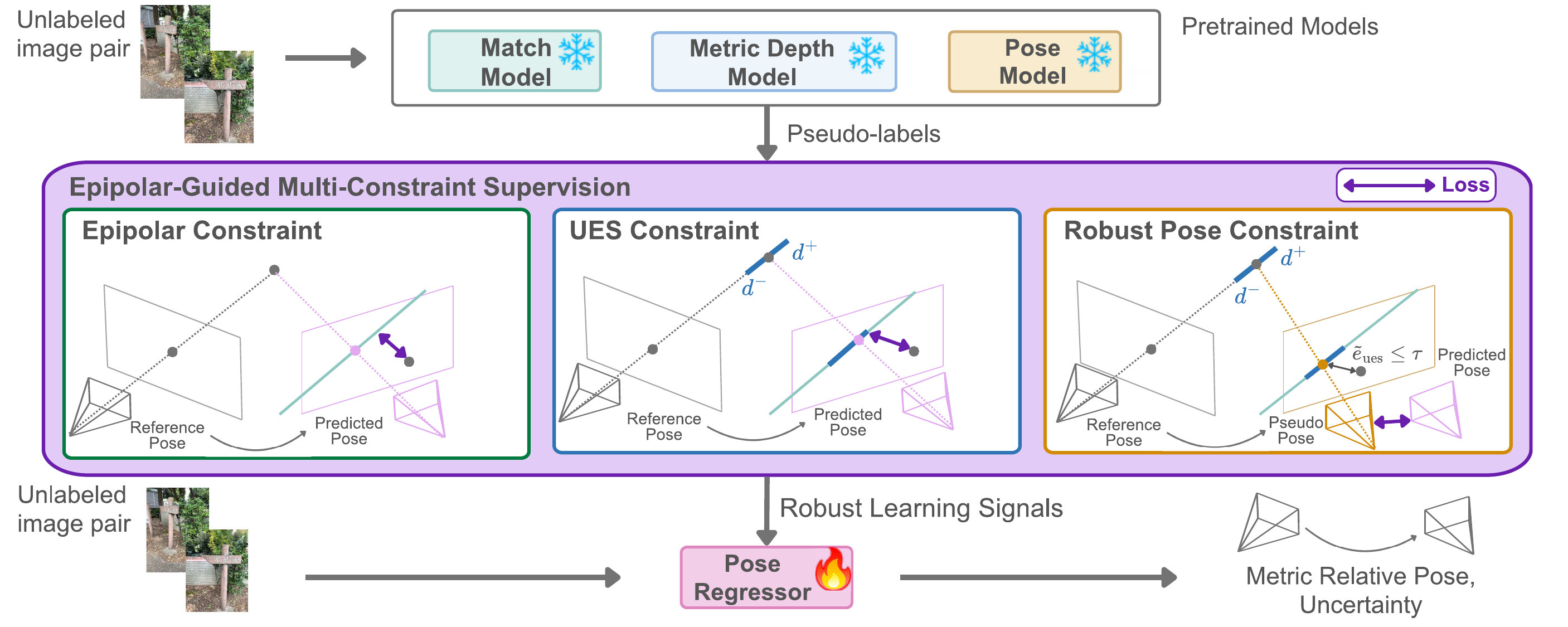}
  \caption{\textbf{Method overview.}
Correspondences, depth and confidence, and relative poses from pretrained models are converted into robust learning signals through geometric constraints to train a pose regressor.
The three panels illustrate the geometric constraints; purple arrows indicate the constraint residuals used to compute the losses.
All three constraints are applied jointly.
Inference requires only an image pair and the pose regressor.}
  \label{fig:epifine_overview}
\end{figure*}

\begingroup
  \fontsize{10}{10.9}\selectfont
  \section{Related Work}
\label{sec:related}

\subsection{Metric Relative Pose Estimation}
Metric relative pose estimation recovers relative camera rotation and metric translation from an image pair.
There are two main approaches: correspondence-based methods and direct pose regression methods.

The correspondence-based baselines in Map-Free~\cite{mapfree} combine strong feature matching methods~\cite{sift,superpoint,superglue,loftr} with metric depth from DPT~\cite{dpt} fine-tuned on KITTI~\cite{kitti}.
MicKey~\cite{mickey} jointly predicts correspondences and metric depth using a single model trained without ground-truth depth.
MASt3R~\cite{mast3r} predicts metric pointmaps from image pairs.
These methods can achieve high accuracy when enough reliable correspondences are available, but computing both correspondences and depth at inference time is computationally expensive.

Metric relative pose regression instead predicts rotation and metric translation directly.
Camera relocalization methods regress relative poses between query and retrieved reference images~\cite{balntas2018relocnet,ding2019camnet}.
A Siamese network performs this regression using correlations between features extracted from the two images~\cite{mapfree}.
Geometric cues can be incorporated into the regressor through covisibility segmentation during pretraining~\cite{loiseau2025alligat0r} or sparse keypoint features as inputs~\cite{yin2024srpose}.
A hybrid approach instead combines regressed poses with correspondence-based geometric estimates~\cite{rockwell2024far}.
Multi-view geometric models reconstruct metric pointmaps and estimate metric relative pose even from two images~\cite{mapanything,depthanything3,pi3x}, but their large networks require substantial computation for inference.
Semi-supervised pose regressors estimate metric relative pose between consecutive frames of monocular video~\cite{lai2023xvo,lai2025zerovo}.
They combine ground-truth and pseudo-labeled data to improve generalization across cameras and environments.

We also regress metric relative pose directly, but train the regressor only on unlabeled image pairs using geometric constraints derived from pseudo-labels.

\subsection{Self-supervised Monocular Depth and Pose Estimation}
Self-supervised methods learn depth and pose from monocular video using photometric reconstruction loss~\cite{sfmlearner,monodepthv2}.
This photometric loss can be combined with correspondence-based epipolar~\cite{deep_match_vo1} and reprojection~\cite{deep_match_vo2} losses, or geometric consistency among depth, flow, and pose~\cite{chen2019glnet,geonet,dfnet}.
Other work trains pose with a frozen depth network before jointly fine-tuning both networks~\cite{li2024sense}.

These self-supervised approaches can learn metric relative pose when metric scale information is provided during training.
Previous work uses velocity~\cite{packnet_sfm,li2026sa4depth,gasperini2021r4dyn}, GPS~\cite{chawla2021g2s}, known camera height~\cite{wagstaff2021scale,va_depth}, vehicle-size priors predicted by a pretrained model~\cite{fumet}, or pseudo-depth scaled using LiDAR~\cite{selfodom2024}.

Some methods use predicted geometry to estimate pose at inference time.
Relative pose can be estimated from predicted depth and optical flow using essential matrix estimation or a Perspective-n-Point (PnP) solver~\cite{dfvo}.
Depth, pose, and uncertainty predictions are incorporated into direct visual odometry~\cite{d3vo}.
Another approach alternately updates depth through feature matching along epipolar lines and pose through direct feature alignment~\cite{dualrefine}.

Our method trains the pose regressor using cor\-re\-spon\-dence-based epipolar and reprojection losses instead of photometric reconstruction loss.
These losses provide effective learning signals even for image pairs with large viewpoint changes, without relying on pixel values near the projected locations.
We perform geometric computation with depth and correspondences during training but use only the pose regressor at inference time, enabling fast inference.

\subsection{Depth and Disparity Intervals}
\label{sec:depth-uncertainty-related}
Prior work uses depth or disparity intervals for correspondence search, pose estimation, and positional encoding.
In monocular visual odometry, inverse-depth variance is estimated from assumed correspondence errors and updated across frames to define an epipolar segment~\cite{engel2013semidense,svo}.
Point-to-segment distances are used for pose estimation and bundle adjustment~\cite{herrera2014dtslam}.
The segment extends from the projection at the minimum scene depth to the corresponding vanishing point.

In learning-based stereo matching, lower and upper disparity bounds are predicted~\cite{duggal2019deeppruner}.
The variance of predicted depth/disparity probability distributions is used to adapt the corresponding search ranges~\cite{cheng2020ucs,shen2021cfnet}.
A depth interval is defined using the mean and variance predicted by a pretrained monocular depth model~\cite{bae2022magnet}.
Depth candidates are sampled within this interval and evaluated using feature similarity across views with known camera poses.
Depth intervals are projected into the query view to compute positional encodings for multi-view attention~\cite{wu2026rayrope}.
These intervals are defined by the depth and uncertainty predicted for each image patch.

We derive per-pixel depth intervals from the depth and confidence outputs of pretrained models.
We project the interval endpoints to form UES that account for depth confidence.
UES become longer as the predicted depth error increases, which can limit the influence of depth errors on pose learning.

  \par
\endgroup
\section{Method}
\label{sec:method}

\subsection{Problem Formulation}
\label{sec:problem-formulation}
We aim to train a robust metric relative pose regressor on unlabeled image pairs.
Here, unlabeled means that ground-truth depth and pose annotations are not used for regressor training.
Given two images $I_1$ and $I_2$, the regressor predicts $\hat T=(\hat R,\hat{\mathbf{t}})$, where $\hat R\in\mathrm{SO}(3)$ is a rotation matrix and $\hat{\mathbf{t}}\in\mathbb R^3$ is a translation vector in metric units.
For a 3D point $\mathbf{X}_1$ in the coordinate frame of $I_1$, its predicted coordinates in the frame of $I_2$ are
\begin{equation}
  \hat{\mathbf{X}}_2=\hat R\mathbf{X}_1+\hat{\mathbf{t}}.
  \label{eq:method-pose-transform}
\end{equation}
The regressor also predicts the variances of the translation and rotation errors, denoted by $\hat\sigma_t^2$ and $\hat\sigma_R^2$, respectively.
We assume known camera intrinsic matrices $K_1,K_2\in\mathbb R^{3\times3}$, which are used to construct the training constraints.

During training, frozen pretrained models provide image correspondences, metric depth with confidence, and relative poses as pseudo-labels.
Let $\mathbf{x}_i,\mathbf{y}_i\in\mathbb R^2$ denote corresponding pixel coordinates in $I_1$ and $I_2$, respectively.
We denote the predicted metric depth at $\mathbf{x}_i$ by $d_i$ and its confidence by $c_i$.
We filter the correspondences using MAGSAC~\cite{magsac} to remove outliers and denote the retained set by $\mathcal M(I_1,I_2)$.

The pseudo-poses have an arbitrary but consistent translation scale.
We estimate a single scale factor $s^*$ shared across the entire training dataset by minimizing reprojection error using metric depth.
We define each scaled pseudo-pose as
\begin{equation}
  \widetilde T=(\widetilde R,\widetilde{\mathbf{t}}),
  \qquad
  \widetilde{\mathbf{t}}=s^*\mathbf{t}_{\mathrm{raw}},
  \label{eq:method-scaled-pose}
\end{equation}
where $\mathbf{t}_{\mathrm{raw}}$ is the original translation and $\widetilde R$ is the unchanged rotation.

\subsection{Overview}
Figure~\ref{fig:epifine_overview} shows the pipeline of our method.
We combine pseudo-labels from multiple geometric tasks to supervise a single task: pose regression.
Epipolar-Guided Multi-Constraint Supervision converts these pseudo-labels into three complementary constraints based on epipolar geometry.
We jointly apply these constraints to train the pose regressor on unlabeled image pairs while keeping the pretrained models frozen.
At inference time, the regressor directly predicts metric relative pose.

\subsection{Pose Regressor}
\label{sec:pose-regressor}
Our pose regressor directly predicts metric relative pose from an image pair in a single forward pass, enabling fast inference.
It follows the pose network in Monodepth2~\cite{monodepthv2}.
We concatenate the input images $I_1$ and $I_2$ channel-wise and extract image-pair features using a backbone network.
Four convolutional layers predict $\hat{\mathbf{t}}$ and a rotation quaternion from these features.
We convert the quaternion to $\hat R$ and combine it with $\hat{\mathbf{t}}$ to obtain $\hat T$.
A separate three-layer MLP predicts the error variances $\hat\sigma_t^2$ and $\hat\sigma_R^2$ from the same backbone features.

\subsection{\texorpdfstring{\raggedright}{}Epipolar-Guided Multi-Constraint Supervision}
This section introduces three constraints for training the pose regressor: the Epipolar Constraint, the UES Constraint, and the Robust Pose Constraint.

\subsubsection{Epipolar Constraint}
We penalize the estimated relative pose $\hat T$ for inconsistencies between the matched points and the epipolar lines it induces.
These lines are determined by $\hat T$, $K_1$, and $K_2$.
For each correspondence $(\mathbf{x},\mathbf{y})\in\mathcal M(I_1,I_2)$, we measure the Euclidean distance from each point to the epipolar line in the same image induced by its match.
The error is the square root of the sum of the two squared distances.
The epipolar loss $\mathcal L_{\rm epi}$ is the mean of this error over all valid correspondences.
This loss requires no depth.

\begin{figure}[t]
  \centering
  \includegraphics[width=\linewidth]{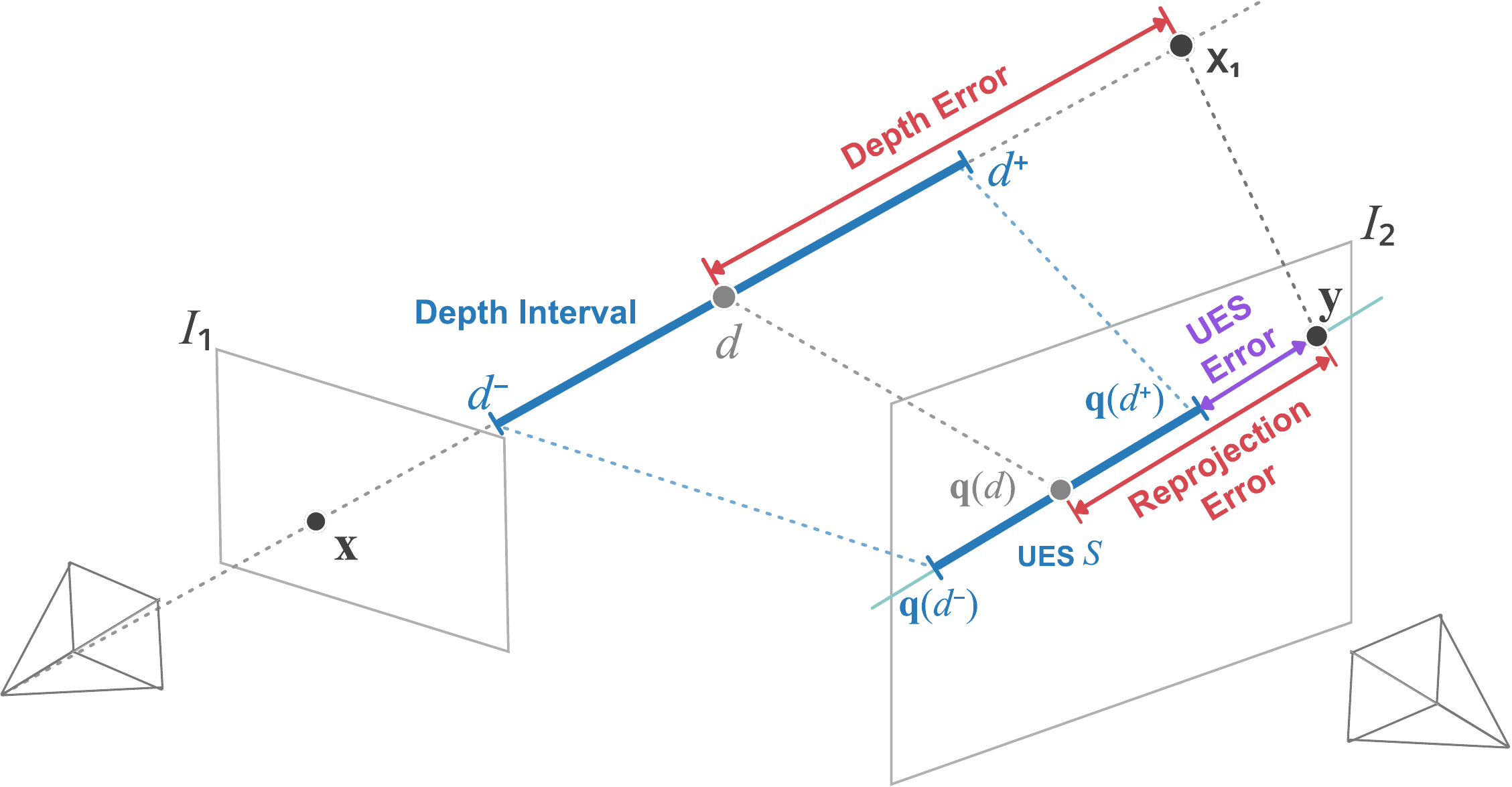}
  \caption{\textbf{Uncertainty-aware Epipolar Segment (UES).}
The predicted depth $d$ and its confidence define a depth interval $[d^-,d^+]$ along the viewing ray of $\mathbf{x}$.
Projecting this interval into $I_2$ gives the UES $S$.
The UES error measures the distance from the correspondence $\mathbf{y}$ to $S$, allowing depth variation within the interval instead of penalizing the standard reprojection error to $\mathbf{q}(d)$.}
  \label{fig:ues}
\end{figure}

\subsubsection{Uncertainty-aware Epipolar Segment Constraint}
The Epipolar Constraint does little to constrain displacement along the epipolar line.
To constrain this displacement, we can use a standard reprojection loss based on a single predicted depth.
However, it can penalize even the correct pose when the depth pseudo-label is noisy.
Therefore, minimizing this loss can move the estimated pose away from the true pose.
To account for depth uncertainty, we introduce the UES Constraint.
Figure~\ref{fig:ues} shows the UES error as the distance from a correspondence point to an epipolar segment obtained by projecting an uncertainty-aware depth interval.

For point $\mathbf{x}$ and depth $d$ in image $I_1$, the projection into $I_2$ under the estimated pose $\hat T$ is
\begin{equation}
  \mathbf{q}(d)=\pi\!\left(K_2\left[\hat R(dK_1^{-1}\bar{\mathbf{x}})+\hat{\mathbf{t}}\right]\right).
  \label{eq:method-projection}
\end{equation}
Here, $\bar{\mathbf{x}}$ denotes the homogeneous coordinates of $\mathbf{x}$, and $\pi([u,v,w]^{\mathsf T})=(u/w,v/w)$ maps homogeneous coordinates to image coordinates.
The standard reprojection error is the distance from $\mathbf{y}$ to $\mathbf{q}(d)$.
Given a depth interval $[d^-,d^+]$, constructed from confidence as described below, we project its endpoints to form the epipolar segment $S$ connecting $\mathbf{q}(d^-)$ and $\mathbf{q}(d^+)$.

To construct this interval, we convert the pretrained depth model's confidence $c$ into an error tolerance and use this tolerance to determine the range of allowed depths.
We consider depth models that learn confidence by minimizing the following per-pixel loss during pretraining:
\begin{equation}
  \ell_{\rm conf}(c,d,z^*)=\left|g(c)-E(z^*/d)\right|.
  \label{eq:method-confidence-loss}
\end{equation}
Here, $z^*$ is the ground-truth depth, and $g$ is a model-specific transformation of the confidence output.
This loss trains $g(c)$ to predict the depth error $E(z^*/d)$.
The error measure $E$ expresses depth prediction error in terms of the ratio of true depth to predicted depth; it is nonnegative and satisfies $E(1)=0$.

Based on this interpretation of $g(c)$, we use $u=\max(0,g(c))$ as the error tolerance.
We express a possible depth as $rd$, where $r>0$ scales the predicted depth $d$.
We include this depth in the interval if the corresponding prediction error $E(r)$ does not exceed the tolerance $u$.
For the error measure $E(r)$ used here, these allowed ratios form a closed interval when $c$ is finite and positive:
\begin{equation}
  E(r)\leq u
  \Longleftrightarrow
  r\in\left[1-\delta^-(u),\,1+\delta^+(u)\right].
  \label{eq:method-relative-tolerance}
\end{equation}
The tolerances $\delta^-(u)$ and $\delta^+(u)$ specify the allowed relative decrease and increase from the predicted depth $d$, respectively.
Applying these tolerances to $d$ gives the depth interval endpoints:
\begin{equation}
  d^{\pm}(d,u)=\max\!\left(\epsilon,d\left[1\pm\delta^{\pm}(u)\right]\right),
  \label{eq:method-depth-interval}
\end{equation}
where $\epsilon$ is a small positive constant that keeps both endpoints positive.
This interval specifies the allowed depth variation during pose training.
Within this interval, a depth closer to $d$ is not necessarily closer to the ground truth, so we allow all depths equally.
Appendix~\ref{sec:supp-depth-intervals} provides the depth interval formulas for each depth model.

In addition to constructing the depth interval, we use confidence to select the depth pseudo-labels used for supervision, excluding unreliable predictions in regions at effectively infinite depth, such as the sky.
Let $\mathcal D$ index all depth predictions across the training data, where $(I,\mathbf{p})$ identifies the prediction at location $\mathbf{p}$ in image $I$.
We select the top 80\% of these predictions by confidence and denote their index set by $\mathcal D_{80}$.
For projection from $I_1$ to $I_2$, we define
\begin{equation}
  \begin{aligned}
    \mathcal M_{\rm ues}(I_1,I_2)=\bigl\{&(\mathbf{x}_i,\mathbf{y}_i)\in\mathcal M(I_1,I_2)\\
    &\mid (I_1,\mathbf{x}_i)\in\mathcal D_{80}\bigr\}.
  \end{aligned}
  \label{eq:method-ues-correspondences}
\end{equation}

Finally, we define the UES loss as the mean UES error over the retained correspondences:
\begin{equation}
  \mathcal L_{\rm ues}=\frac{1}{|\mathcal M_{\rm ues}(I_1,I_2)|}
  \sum_{(\mathbf{x}_i,\mathbf{y}_i)\in\mathcal M_{\rm ues}(I_1,I_2)}\operatorname{dist}(\mathbf{y}_i,S_i).
  \label{eq:method-tolerated}
\end{equation}
Here, $S_i$ is the epipolar segment constructed for correspondence $(\mathbf{x}_i,\mathbf{y}_i)$ using its depth interval and the estimated pose $\hat T$.
The UES error $\operatorname{dist}(\mathbf{y}_i,S_i)$ is the Euclidean distance from $\mathbf{y}_i$ to the closest point on $S_i$.
We use a correspondence in the UES loss only if both endpoints of its depth interval lie in front of the target camera.

\subsubsection{Robust Pose Constraint}
The UES Constraint treats all depths whose projections lie on the epipolar segment equally.
To reduce the resulting pose ambiguity, we use pseudo-poses to directly constrain rotation and translation.
Because pseudo-poses also contain errors, we filter them by geometric consistency with UES.

We construct UES with the scaled pseudo-pose $\widetilde T$ in place of the estimated pose and define $\widetilde e_{\rm ues}$ as the average of the mean UES errors for $I_1\to I_2$ and $I_2\to I_1$, each computed using Eq.~\eqref{eq:method-tolerated}.
We use the scaled pseudo-pose as a regression target only when $\widetilde e_{\rm ues}\le\tau$, where $\tau$ is the filtering threshold.
This filtering accounts for depth uncertainty.

For each filtered pseudo-pose, we define translation and rotation losses as
\begin{equation}
  \mathcal L_t=\frac{1}{3}\|\hat{\mathbf{t}}-\widetilde{\mathbf{t}}\|_1,
  \quad
  \mathcal L_R=\arccos\!\left(\frac{\operatorname{tr}(\hat R^{\mathsf T}\widetilde R)-1}{2}\right)
  \label{eq:method-pose}
\end{equation}
where $\mathcal L_t$ is the mean absolute translation error after scaling and $\mathcal L_R$ is the relative rotation angle between the estimated pose and the pseudo-pose.

We also supervise the predicted variances of the translation and rotation errors with a Gaussian negative log-likelihood loss~\cite{blumenkamp2025covisnet,nix1994meanvariance,kendall2017uncertainties}:
\begin{equation}
  \mathcal L_{\rm unc}
  =\frac12\left[
    \frac{\left\|\hat{\mathbf{t}}-\widetilde{\mathbf{t}}\right\|_2^2}{3\hat{\sigma}_t^2}
    +\frac{\mathcal L_R^2}{\hat{\sigma}_R^2}
    +\log\!\left(\hat{\sigma}_t^2\hat{\sigma}_R^2\right)
  \right].
  \label{eq:method-uncertainty}
\end{equation}
To represent translation uncertainty with a single scalar, we use a shared variance $\hat{\sigma}_t^2$ across the three axes.
We average the translation Gaussian NLLs over the three axes.

We combine the pose and uncertainty losses as
\begin{equation}
  \mathcal L_{\rm pose}=
  \begin{cases}
    \lambda_t\mathcal L_t+\lambda_R\mathcal L_R
    +\lambda_{\rm unc}\mathcal L_{\rm unc},
    &\widetilde e_{\rm ues}\le\tau,\\[6pt]
    0,
    &\widetilde e_{\rm ues}>\tau.
  \end{cases}
  \label{eq:method-pose-loss}
\end{equation}

\begin{table*}[t]
  \centering
  \caption{\textbf{Metric relative pose estimation on the Map-Free Dataset.}
The Train column specifies the training setting: D uses ground truth, T denotes zero-shot inference, and P denotes training on unlabeled image pairs using pseudo-labels.
T/P methods are grouped by whether their latency exceeds 100\,ms.
Best results are bold within D and within each T/P latency group.
A checkmark under Metric Scale indicates that the method recovers metric scale on its own.
Other methods recover metric scale with DPT~\cite{dpt}, following Map-Free~\cite{mapfree}, except RoMa + Metric3Dv2, which uses Metric3Dv2 \mbox{ViT-G}~\cite{metric3dv2}.
Latency is measured per image pair and includes depth estimation time for methods that require depth to recover metric scale.
  }
  \label{tab:mapfree-relative-pose}
  \small
  \setlength{\tabcolsep}{3pt}
  \renewcommand{\arraystretch}{1.15}
  \begin{tabular*}{\textwidth}{@{\extracolsep{\fill}}lccccccccc@{}}
      \toprule
       & & &
       & \multicolumn{2}{c}{VCRE (90\,px)}
       & \multicolumn{2}{c}{Pose (25\,cm, $5^\circ$)}
       & \multicolumn{2}{c}{Median Error} \\
      \cmidrule(lr){5-6}\cmidrule(lr){7-8}\cmidrule(lr){9-10}
      Method & Train & \shortstack{Metric\\Scale} & \shortstack{Latency\\(ms) $\downarrow$}
       & AUC $\uparrow$ & \shortstack{Prec.\\(\%) $\uparrow$}
       & AUC $\uparrow$ & \shortstack{Prec.\\(\%) $\uparrow$}
       & \shortstack{Rep.\\(px) $\downarrow$} & \shortstack{Trans. (m) /\\Rot. ($^\circ$) $\downarrow$} \\
      \midrule
      RPR [$R(\mathrm{6D})+t$]~\cite{mapfree}
       & D & $\checkmark$ & \textbf{4.7} & 0.40 & 40.2 & 0.06 & 6.1
       & 147.1 & 1.68 / 22.5 \\
      MicKey~\cite{mickey}
       & D & $\checkmark$ & 62.2 & 0.74 & 49.2 & 0.28 & 12.0
       & 126.9 & 1.59 / 26.0 \\
      MASt3R~\cite{mast3r}
       & D & $\checkmark$ & 75.2 & \textbf{0.93} & \textbf{79.3} & \textbf{0.74} & \textbf{54.7}
       & \textbf{48.8} & \textbf{0.37} / \textbf{2.2} \\
      \midrule
      SuperPoint~\cite{superpoint} - SuperGlue~\cite{superglue}
       & T & & 24.7 & 0.60 & 36.2 & 0.35 & 16.8
       & 160.3 & 1.88 / 25.4 \\
      LoFTR~\cite{loftr}
       & T & & 59.2 & 0.62 & 34.7 & 0.35 & 15.5
       & 167.6 & 1.99 / 30.6 \\
      DUSt3R~\cite{dust3r}
       & T & & 75.7 & 0.70 & 50.4 & 0.39 & 21.4
       & 115.8 & \textbf{0.99} / 7.1 \\
      MapAnything~\cite{mapanything}
       & T & $\checkmark$ & 55.0 & 0.52 & 51.8 & 0.21 & 21.4
       & \textbf{107.3} & 1.02 / \textbf{5.7} \\
      Ours
       & P & $\checkmark$ & \textbf{15.2} & \textbf{0.78} & \textbf{53.1} & \textbf{0.45} & \textbf{23.6}
       & 107.9 & 1.34 / 14.1 \\
      \midrule
      RoMa~\cite{roma}
       & T & & \textbf{161.0} & 0.67 & 45.7 & 0.41 & 22.9
       & 128.9 & 1.23 / \textbf{11.2} \\
      RoMa~\cite{roma} + Metric3Dv2~\cite{metric3dv2}
       & T & & 979.6 & \textbf{0.87} & \textbf{63.2} & \textbf{0.66} & \textbf{39.8}
       & \textbf{80.8} & \textbf{0.83} / 11.9 \\
      \bottomrule
  \end{tabular*}
\end{table*}

\subsubsection{Joint Training Objective}
For each image pair, we minimize
\begin{equation}
  \mathcal L=\lambda_{\rm epi}\mathcal L_{\rm epi}
  +\lambda_{\rm ues}\mathcal L_{\rm ues}+\mathcal L_{\rm pose}.
  \label{eq:method-objective}
\end{equation}
Here, each $\lambda$ is a loss weight.
Pose and uncertainty losses use only the filtered pseudo-poses.
The Epipolar and UES losses apply to all image pairs, regardless of whether their pseudo-poses pass filtering.
All losses are computed in both directions of each image pair and then averaged.
All three losses are applied jointly from the start of training.

\section{Experiments}
We evaluate our method's pose accuracy, confidence estimation, and inference latency on Map-Free~\cite{mapfree}, and its odometry accuracy on KITTI~\cite{kitti}.
\label{sec:experiments}
\subsection{Implementation Details}
To generate pseudo-labels, we use RoMa~\cite{roma} for correspondences, \mbox{Metric3Dv2} \mbox{ViT-G}~\cite{metric3dv2} for depth and confidence, and MapAnything~\cite{mapanything} for relative poses.
Although MapAnything predicts metric relative poses, we rescale its translations using Eq.~\eqref{eq:method-scaled-pose} to match the scale of Metric3Dv2 depth.
None of the three models were trained on KITTI or Map-Free, the datasets used in our evaluation.
We run each pretrained model on images at their original resolution.
The pose regressor is trained using AdamW~\cite{loshchilov2019adamw} with learning-rate warmup followed by cosine annealing~\cite{loshchilov2017sgdr}.
Training and evaluation are performed on an NVIDIA RTX 5090 GPU.
Dataset-specific training details are provided in Appendix~\ref{sec:supp-training-details}.

\subsection{Map-Free Dataset}
Our main comparison is between our regressor and zero-shot baselines.
The zero-shot baselines use pretrained models that have not been trained on Map-Free, whereas our method trains a pose regressor on unlabeled image pairs from Map-Free using pseudo-labels.
We also include methods trained with Map-Free ground truth for reference.

\subsubsection{Evaluation Protocol}
The Map-Free Dataset~\cite{mapfree} contains 655 outdoor scenes with diverse capture conditions and viewpoints, split into 460 training, 65 validation, and 130 test scenes.
Each training scene contains two image sequences with ground-truth poses for all images.
Validation and testing require estimating the metric relative pose between a single reference image and a query image.
We train on the training split using pseudo-labels without ground-truth data.
We evaluate on the test set.

Following Map-Free~\cite{mapfree}, we evaluate pose accuracy using Virtual Correspondence Reprojection Error (VCRE).
VCRE averages the pixel distances between virtual 3D points projected using ground-truth and estimated poses.
We count estimates with VCRE below 90\,px, corresponding to 10\% of the evaluation image diagonal, as successful and report the fraction of successful pairs among all evaluation pairs as Precision.
To evaluate confidence, we reject pose estimates below a confidence threshold.
For each threshold, we plot the success rate among retained estimates against the fraction of evaluation pairs retained.
We report the area under this curve (AUC).
Precision and AUC are also reported for pose errors, where success requires both translation error below 25\,cm and rotation error below $5^\circ$.
Means of per-scene medians are reported for VCRE, translation error, and rotation error.

\subsubsection{Quantitative Comparison}

Table~\ref{tab:mapfree-relative-pose} compares pose accuracy and inference latency on the Map-Free test set.
The Train column indicates ground-truth training (D), zero-shot inference (T), or pseudo-label training (P).
A checkmark under Metric Scale indicates that the method recovers metric scale on its own.
Other methods recover scale using monocular depth from DPT~\cite{dpt}, except RoMa + Metric3Dv2, which uses Metric3Dv2 \mbox{ViT-G}~\cite{metric3dv2}.
T/P methods are grouped by whether their latency exceeds 100\,ms per pair.
Among T/P methods, RoMa + Metric3Dv2 performs best on many metrics but has much higher latency due to depth estimation.
Within the faster T/P group, our method achieves the highest AUC and Precision for both VCRE and pose accuracy.
Its median reprojection error is only 0.6\,px higher than that of MapAnything.
Our method is also the fastest in this group at 15.2\,ms per pair.
Despite training on unlabeled image pairs, our method also outperforms the D-group methods RPR and MicKey on every accuracy metric.
These results demonstrate accurate pose regression with effective confidence estimation while maintaining low inference latency.

\subsection{KITTI Odometry Dataset}

\subsubsection{Evaluation Protocol}
On the KITTI Odometry Dataset, we compare our method with approaches that learn depth and relative pose using photometric reconstruction loss.
We follow the experimental setup of Monodepth2~\cite{monodepthv2}, using Seq.\ 00--08 for training and Seq.\ 09--10 for evaluation.
All compared methods are trained on KITTI without ground-truth depth or pose annotations.
Input pairs consist of consecutive video frames, resized to $640\times192$ for both training and evaluation.
The pose regressor has the same architecture as Monodepth2~\cite{monodepthv2}.
To focus on training methods, we compare only methods trained and evaluated under identical conditions.

Following~\cite{dualrefine,scipad}, we report translation error $t_{\rm err}$, rotation error $r_{\rm err}$, and Absolute Trajectory Error (ATE) for odometry evaluation.
For metric evaluation, we compare methods that estimate metric scale.
We align estimated trajectories to ground truth using the Umeyama method~\cite{umeyama} without scale correction, then evaluate the errors.
Most methods that learn depth and relative pose using photometric reconstruction loss estimate trajectories at an arbitrary but consistent scale.
For comparison with these methods, we use Umeyama alignment with a similarity transformation that also includes scale.

\begin{table}[htbp]
  \centering
  \caption{\textbf{Odometry estimation on the KITTI Odometry Dataset.}
Metric evaluation preserves the estimated scale, whereas scale-aligned evaluation adjusts it to match ground truth.
$t_{\rm err}$, $r_{\rm err}$, and ATE are measured in \%, $^\circ$/100\,m, and meters, respectively.
Lower is better for all metrics.}
  \label{tab:kitti-odometry}
  \def\kittiMetricRows{FUMET--VADepth~\cite{fumet,va_depth}
      & 5.9 & \textbf{1.4} & 23.6
      & 10.5 & 2.4 & 23.5 \\
    VADepth~\cite{va_depth}
      & 9.6 & 3.0 & 72.3
      & 13.2 & 4.9 & 27.5 \\
    SA4Depth~\cite{li2026sa4depth}
      & 37.5 & 15.7 & 217.5
      & 35.9 & 18.1 & 79.0 \\
    \kittiMethodSeparator
    Ours
      & \textbf{5.2} & 1.8 & \textbf{14.9}
      & \textbf{4.4} & \textbf{1.3} & \textbf{10.0} \\
}

  \def\kittiScaleAlignedRows{DepthFormer~\cite{guizilini2022depthformer}
      & 5.3 & \textbf{0.9} & 22.9
      & 4.9 & \textbf{1.2} & 7.0 \\
    ProDepth~\cite{prodepth}
      & 5.1 & 1.4 & 24.8
      & 7.6 & 2.2 & 10.3 \\
    Monodepth2~\cite{monodepthv2}
      & 8.2 & 1.8 & 38.7
      & 8.4 & 3.2 & 12.4 \\
    Lite-Mono~\cite{litemono}
      & 9.1 & 2.0 & 43.3
      & 8.9 & 3.2 & 13.3 \\
    SC-Depth~\cite{scdepthv3}
      & 9.0 & 3.1 & 31.3
      & 10.5 & 3.7 & 14.1 \\
    ManyDepth~\cite{manydepth}
      & 13.4 & 2.9 & 62.0
      & 10.2 & 4.3 & 16.4 \\
    \kittiMethodSeparator
    Ours
      & \textbf{4.3} & 1.8 & \textbf{13.5}
      & \textbf{2.9} & 1.3 & \textbf{4.7} \\
}

  \small
  \setlength{\tabcolsep}{2.5pt}
  \def\kittiMethodSeparator{}
  \begin{tabular*}{\columnwidth}{@{\extracolsep{\fill}}lccc@{\hspace{6pt}}ccc@{}}
    \toprule
    & \multicolumn{3}{c}{Sequence 09} & \multicolumn{3}{c}{Sequence 10} \\
    \cmidrule(lr){2-4}\cmidrule(lr){5-7}
    Method & $t_{\rm err}$ & $r_{\rm err}$ & ATE
         & $t_{\rm err}$ & $r_{\rm err}$ & ATE \\
    \midrule
    \multicolumn{7}{@{}l}{\textit{Metric}} \\
    \kittiMetricRows
    \midrule
    \multicolumn{7}{@{}l}{\textit{Scale-aligned}} \\
    \kittiScaleAlignedRows
    \bottomrule
  \end{tabular*}
\end{table}

\subsubsection{Odometry Evaluation}
\label{sec:kitti-odometry-evaluation}
Table~\ref{tab:kitti-odometry} reports odometry results in both metric and scale-aligned settings.
In the metric setting, our method achieves the lowest translation error and ATE on Seq.\ 09 and the lowest errors on all three metrics on Seq.\ 10.
VADepth~\cite{va_depth} and SA4Depth~\cite{li2026sa4depth} recover metric scale using known camera height and velocity measurements, respectively.
Our method and FUMET~\cite{fumet} learn metric scale from pretrained models, without additional measurements or known physical dimensions.

In the scale-aligned setting, our method achieves the lowest translation error and ATE on both sequences.
DepthFormer achieves the lowest rotation error, but our rotation error on Seq.\ 10 is only $0.1^\circ/100\,\mathrm{m}$ higher.
Estimated trajectories for both settings are shown in Appendix~\ref{sec:supp-kitti}.

\section{Analysis}
\label{sec:analysis}

\subsection{Ablation Study}
\begin{table*}[tp]
  \centering
  \caption{\textbf{Comparison and ablation of geometric supervision on the Map-Free Dataset.}
Checkmarks indicate the full constraints; dashes indicate their absence.
For the UES Constraint, \emph{w/o interval} uses the standard reprojection loss.
For the Robust Pose Constraint, \emph{w/o filtering} applies the pose and uncertainty losses without pseudo-pose filtering.}
  \label{tab:mapfree-ablation}
  \begingroup
  \small
  \setlength{\tabcolsep}{2pt}
  \renewcommand{\arraystretch}{1.15}
  \resizebox{\textwidth}{!}{\begin{tabular}{@{}lcccccccccc@{}}
    \toprule
      & & &
      & \multicolumn{2}{c}{VCRE (90\,px)}
      & \multicolumn{2}{c}{Pose (25\,cm, $5^\circ$)}
      & \multicolumn{3}{c}{Median Error} \\
    \cmidrule(lr){5-6}\cmidrule(lr){7-8}\cmidrule(lr){9-11}
    Configuration & \shortstack{Epipolar\\Constraint} & \shortstack{UES\\Constraint}
      & \shortstack{Robust Pose\\Constraint}
      & AUC $\uparrow$ & \shortstack{Prec.\\(\%) $\uparrow$}
      & AUC $\uparrow$ & \shortstack{Prec.\\(\%) $\uparrow$}
      & \shortstack{Rep.\\(px) $\downarrow$} & \shortstack{Trans.\\(m) $\downarrow$} & \shortstack{Rot.\\($^\circ$) $\downarrow$} \\
    \midrule
    (a) Pose only
      & --- & --- & w/o filtering
      & 0.63 & 38.7 & 0.20 & 8.1 & 150.0 & 1.60 & 18.4 \\
    (b) Epipolar + Reproj.
      & $\checkmark$ & w/o interval & ---
      & 0.52 & 51.9 & 0.17 & 16.5 & 112.1 & 1.46 & 20.1 \\
    (c) Reproj. + Pose
      & --- & w/o interval & w/o filtering
      & 0.66 & 43.2 & 0.22 & 8.7 & 135.7 & 1.61 & 19.1 \\
    (d) All
      & $\checkmark$ & w/o interval & w/o filtering
      & 0.69 & 44.6 & 0.24 & 10.1 & 132.2 & 1.52 & 16.6 \\
    \midrule
    (e) UES
      & $\checkmark$ & $\checkmark$ & w/o filtering
      & 0.72 & 47.1 & 0.26 & 11.3 & 123.6 & 1.60 & 18.7 \\
    (f) Full
      & $\checkmark$ & $\checkmark$ & $\checkmark$
      & 0.78 & 53.1 & 0.45 & 23.6 & 107.9 & 1.34 & 14.1 \\
    \bottomrule
  \end{tabular}}
  \endgroup
\end{table*}

We ablate the geometric constraints and their components on Map-Free to assess their contributions.
Table~\ref{tab:mapfree-ablation} summarizes the configurations and results.
In the table, \emph{w/o filtering} denotes the Robust Pose Constraint without pseudo-pose filtering, while \emph{w/o interval} denotes the UES Constraint using the standard reprojection error.
Configuration (e) adds depth intervals to (d), while (f) adds pseudo-pose filtering to (e).
For configurations without $\mathcal L_{\rm unc}$, we compute AUC with all confidence scores set to 1.

Adding direct pose supervision to (b), as in (d), reduces rotation error but increases reprojection and translation errors.
Both VCRE Precision and Pose Precision also decrease.
Simply combining constraints therefore does not improve every metric.
Our method (f) outperforms both (b) and (d) on every metric.
Compared with (d), VCRE Precision increases from 44.6\% to 53.1\%, while Pose Precision increases from 10.1\% to 23.6\%.
These gains reflect a higher proportion of accurate pose estimates.
The improvement from (d) to (f) demonstrates the combined benefit of the UES Constraint and pseudo-pose filtering.
A comparison of our method with a variant using the standard reprojection loss and pseudo-pose filtering is provided in Appendix~\ref{sec:supp-mapfree-reprojection}.

\subsection{Analysis of UES}
\label{sec:tolerance-width-analysis}
\begin{figure}[t]
  \centering
  \captionsetup{skip=5pt,belowskip=-9pt}
  \includegraphics[width=\linewidth]{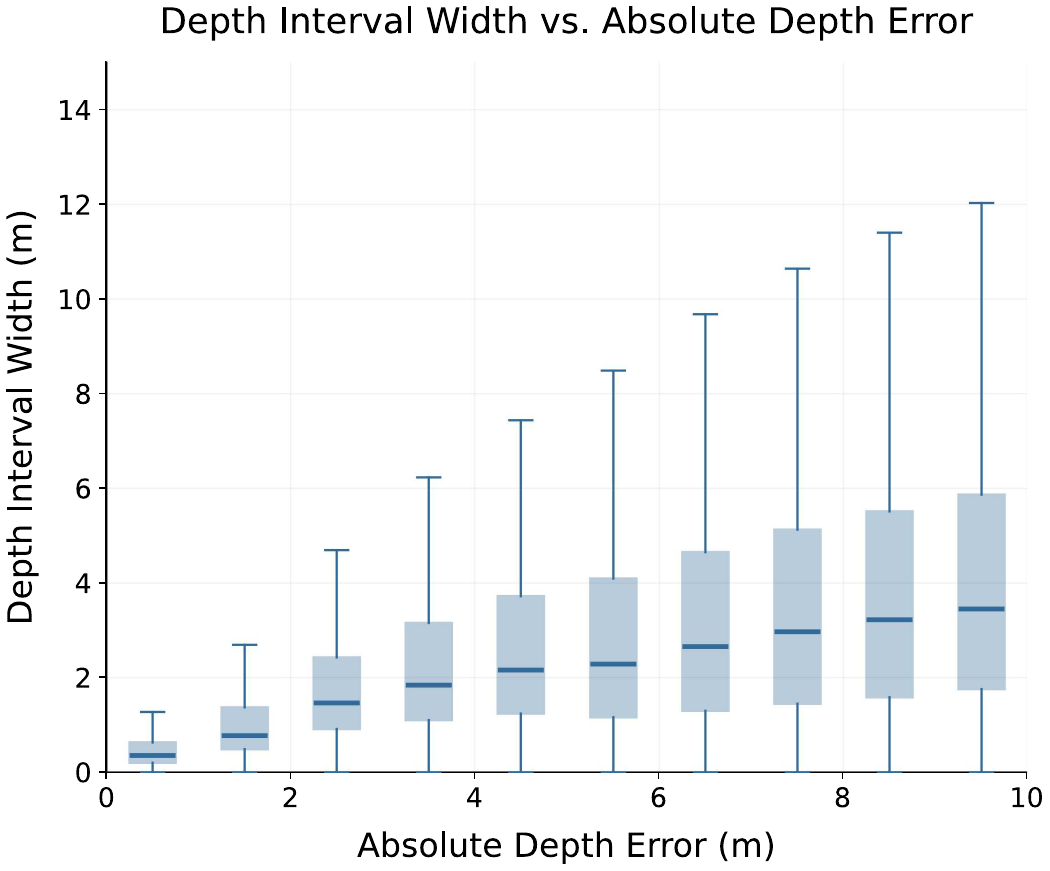}
  \caption{\textbf{Absolute depth error and interval width.}
The box plots show depth interval width distributions in 1\,m bins of absolute depth error.
Boxes span the 25th--75th percentiles, and the lines inside mark the medians.
Whiskers extend to the most extreme values within 1.5 times the interquartile range from the box edges.}
  \label{fig:depth-error-tolerance}
\end{figure}

We analyze how depth interval width varies with depth prediction error.
This analysis uses 25,516 KITTI training images, with depth $d$ and confidence $c$ predicted by Metric3Dv2~\cite{metric3dv2} and LiDAR depth $z_{\rm gt}$ as the reference.
We define absolute depth error as $|z_{\rm gt}-d|$ and interval width as $d^+-d^-$, the difference between the endpoints in Eq.~\eqref{eq:method-depth-interval}.
Both quantities are measured in meters.
Figure~\ref{fig:depth-error-tolerance} shows that the median interval width increases with depth prediction error.
With these wider intervals, the UES loss reduces the penalties caused by large depth errors, helping prevent the pose regressor from overfitting to noisy depth pseudo-labels.

\section{Limitations}
\label{sec:limitations}
Constructing UES requires a monocular depth model whose confidence map represents depth error.
Several pretrained models~\cite{metric3dv2,unik3d,unidepthv2,depthanything3} satisfy this requirement.
Adding an uncertainty head could extend our method to other depth models, but would require additional training with ground-truth depth~\cite{blumenkamp2025covisnet,nix1994meanvariance,kendall2017uncertainties}.

\section{Conclusion}
\label{sec:conclusion}
We presented Epipolar-Guided Multi-Constraint Supervision for training a metric relative pose regressor on unlabeled image pairs.
It converts predictions from pretrained models for different geometric tasks into complementary constraints based on epipolar geometry.
The UES Constraint accommodates depth uncertainty through depth intervals, while the Robust Pose Constraint reduces pose ambiguity using geometrically filtered pseudo-poses.
The resulting regressor predicts metric relative pose and confidence directly from an image pair in a single forward pass.
On Map-Free, it outperforms most zero-shot baselines in AUC and precision while running faster than all of them at 15.2\,ms per pair.
On KITTI, it achieves the lowest translation error and ATE among the compared methods in both metric and scale-aligned evaluations.
These results demonstrate effective learning from noisy geometric predictions while retaining the efficiency of direct pose regression.

\appendix
\twocolumn[{\centering
  {\LARGE\bfseries Supplementary Material\par}
  \vspace{1em}
}]
\section{Training Details}
\label{sec:supp-training-details}
We describe the training details for each of the two datasets, Map-Free~\cite{mapfree} and KITTI Odometry~\cite{kitti}.

\subsection{Map-Free Dataset}
The pose regressor uses a DINOv3~\cite{dinov3} backbone with input images resized to $368\times480$.
Training runs for 4 epochs with a peak learning rate of $1\times10^{-5}$ and a batch size of 8.
The pseudo-pose filtering threshold is $\tau=12$\,px.

Each training sequence is subsampled at 10-frame intervals, after which pretrained models generate pseudo-labels for all image pairs within each scene.
Pairs with 100 or fewer correspondences are excluded.

\subsection{KITTI Odometry Dataset}
To match the comparison methods, the pose regressor follows the Monodepth2~\cite{monodepthv2} architecture with a ResNet-18~\cite{resnet} backbone.
Its rotation head is modified to directly predict an axis-angle vector rather than a quaternion.
We also omit the pose uncertainty head and its loss $\mathcal L_{\rm unc}$.
Training runs for 50 epochs with a peak learning rate of $1\times10^{-3}$ and a batch size of 128.
The pseudo-pose filtering threshold is $\tau=2$\,px.

\section{Comparison with Standard Reprojection Loss}
\label{sec:supp-mapfree-reprojection}
To evaluate the benefit of UES for pose regression, we compare the UES loss with the standard reprojection loss.
Each method uses its corresponding error both to compute the loss and to filter pseudo-poses.
Let $I_1$ and $I_2$ denote the two input images.
For each matched pixel in $I_1$, the baseline directly reprojects the 3D point derived from the estimated depth into $I_2$ using the relative camera pose.
The reprojection error is the pixel distance between the reprojected point and the correspondence point in $I_2$.

Each filter accepts a pseudo-pose for direct supervision if its mean bidirectional error $e$ satisfies $e \leq \tau$.
For a fair comparison, we choose $\tau$ for each method so that both filters accept pseudo-poses for almost the same fraction of training pairs.
The fractions reported in Table~\ref{tab:supp-mapfree-reprojection} are 21.64\% for UES and 21.90\% for standard reprojection.
We conduct this experiment on the Map-Free dataset.

Table~\ref{tab:supp-mapfree-reprojection} shows that UES outperforms standard reprojection on all metrics.
In particular, UES raises Pose Precision by 2.7 percentage points (from 20.9\% to 23.6\%) and reduces median VCRE by 5.6\,px (from 113.5 to 107.9\,px).
Median pose errors also fall by 13\% for translation (from 1.54 to 1.34\,m) and 19\% for rotation (from $17.4^\circ$ to $14.1^\circ$).
These results demonstrate the benefit of using UES to train the pose regressor.

\begin{table}[htbp]
  \centering
  \caption{\textbf{Standard reprojection and UES on Map-Free.}
  The first two rows describe each method's pseudo-pose filtering threshold $\tau$ and give the percentage of training pairs retained for direct supervision.
  The success thresholds used to compute precision are 90\,px for VCRE and 25\,cm and $5^\circ$ for pose.}
  \label{tab:supp-mapfree-reprojection}
  \small
  \begin{tabular*}{\linewidth}{@{\extracolsep{\fill}}lrr@{}}
    \toprule
    & \shortstack[r]{Standard\\reprojection} & UES \\
    \midrule
    Filtering threshold $\tau$ (px) & 18 & 12 \\
    Pseudo-poses retained (\%) & 21.90 & 21.64 \\
    \midrule
    VCRE AUC $\uparrow$ & 0.776 & \textbf{0.783} \\
    VCRE Precision (\%) $\uparrow$ & 51.1 & \textbf{53.1} \\
    Pose AUC $\uparrow$ & 0.435 & \textbf{0.453} \\
    Pose Precision (\%) $\uparrow$ & 20.9 & \textbf{23.6} \\
    Median VCRE (px) $\downarrow$ & 113.5 & \textbf{107.9} \\
    Median translation error (m) $\downarrow$ & 1.54 & \textbf{1.34} \\
    Median rotation error ($^\circ$) $\downarrow$ & 17.4 & \textbf{14.1} \\
    \bottomrule
  \end{tabular*}
\end{table}

\section{\texorpdfstring{\raggedright}{}Pose Confidence Estimation and Evaluation}
\label{sec:supp-mapfree-evaluation}

\subsection{Pose Confidence Computation for AUC}
This section describes how we compute the pose confidence score used for both VCRE AUC and Pose AUC.
For each image pair $i$, we derive the pose confidence $q_i$ from the predicted translation error variance $\hat{\sigma}_{t,i}^{2}$ and rotation error variance $\hat{\sigma}_{R,i}^{2}$.
Normalizing these variances by the squared pose-error thresholds gives
\begin{equation}
  v_i=\frac{1}{2}\left(
  \frac{\hat{\sigma}_{t,i}^{2}}{a_t^{2}}
  +
  \frac{\hat{\sigma}_{R,i}^{2}}{a_R^{2}}
  \right),
  \qquad
  q_i=\frac{1}{1+v_i},
\end{equation}
where $a_t=0.25\,\mathrm{m}$ and $a_R=5^\circ$ are set according to the pose-error thresholds in the Map-Free evaluation protocol~\cite{mapfree}.
Lower normalized uncertainty therefore yields higher confidence.

\subsection{Pose Confidence Reliability}
\begin{figure}[htbp]
  \centering
  \includegraphics[width=\linewidth]{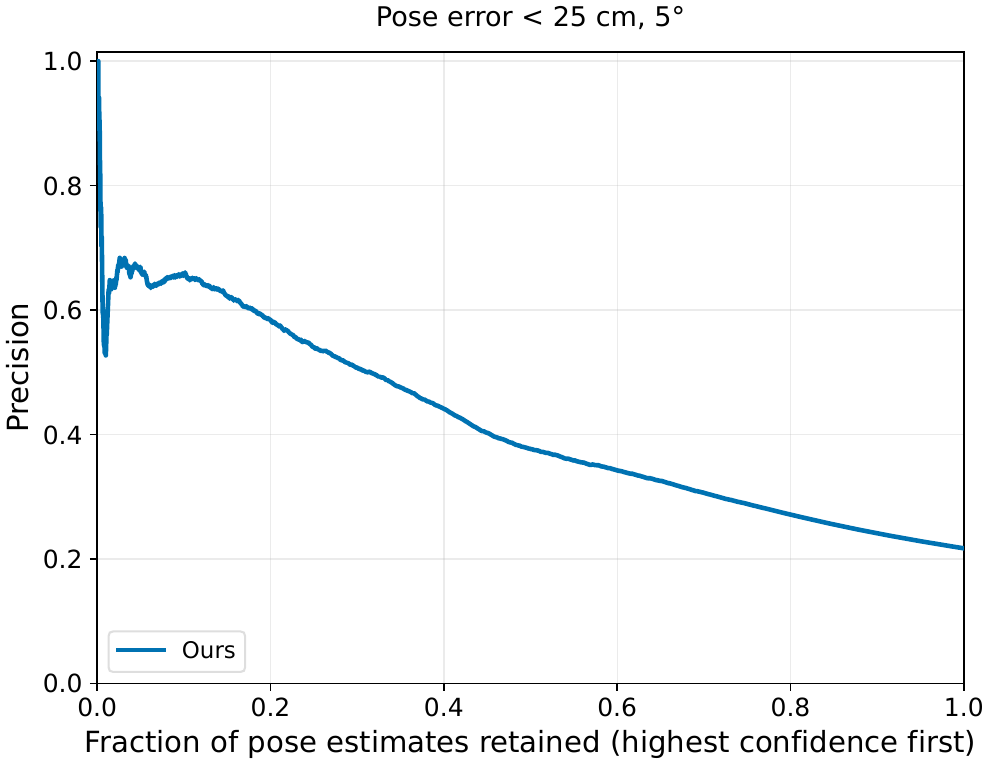}
  \caption{\textbf{Precision of pose estimates ranked by confidence.}
Precision is the fraction of retained poses with translation error below 25\,cm and rotation error below $5^\circ$.
Estimates are ranked in descending order of confidence $q_i$.
The horizontal axis shows the fraction of all pose estimates used to compute precision.
For example, at $x=0.2$, we use only the 20\% of estimates with the highest confidence.}
  \label{fig:supp-mapfree-confidence}
\end{figure}

We evaluate how well the predicted confidence identifies accurate pose estimates.
Figure~\ref{fig:supp-mapfree-confidence} shows pose precision against the fraction of confident estimates for 7,403 reference--query pairs from all 65 Map-Free validation scenes.
We retain estimates in descending order of $q_i$.
Following the Map-Free evaluation protocol~\cite{mapfree}, we compute precision as the proportion of retained estimates whose translation error is below 25\,cm and whose rotation error is below $5^\circ$.

These results show that the confidence scores help identify reliable pose estimates.
Precision reaches 65.7\% for the 10\% of estimates with the highest confidence, compared with 21.7\% over all estimates.
However, precision drops sharply at the left edge of Figure~\ref{fig:supp-mapfree-confidence}, showing that some of the most confident pose estimates are incorrect.

\section{From Confidence to Depth Intervals}
\label{sec:supp-depth-intervals}
This section shows how we convert confidence estimates from a depth model into depth intervals.
Several pretrained monocular metric depth models encode per-pixel estimates of depth error in their confidence maps~\cite{metric3dv2,unik3d,unidepthv2,depthanything3}.
We use these error estimates to construct a depth interval around the predicted depth $d>0$ at each pixel.

At each pixel, $g$ converts the confidence output $c$ into a predicted depth error, and $E$ defines how that error is measured.
Only $g$ and $E$ are model-specific.
We use the nonnegative part of the predicted error, $u=\max(0,g(c))$, as the tolerance.

For a scale factor $r>0$, $E(r)$ measures the error between the scaled depth $rd$ and the prediction $d$, with $E(1)=0$.
Solving $E(r)\leq u$ gives the smallest and largest allowed factors, $1-\delta^-(u)$ and $1+\delta^+(u)$, respectively.
Multiplying the two factors by $d$ and applying the minimum depth $\epsilon=10^{-6}$ gives
\begin{equation}
  d^{\pm}(d,u)=\max\!\left(\epsilon,d\left[1\pm\delta^{\pm}(u)\right]\right).
  \label{eq:supp-depth-interval}
\end{equation}
For a pixel in $I_1$, we project the 3D points at depths $d^-$ and $d^+$ into $I_2$ to obtain the endpoints of the Uncertainty-aware Epipolar Segment (UES).

The interval $[d^-,d^+]$ depends on the predicted depth error.
We use it as an adaptive depth tolerance when training the pose regressor on unlabeled image pairs.
We write $z^*$ for the ground-truth depth used to pretrain each depth model.
We show in more detail how to convert confidence estimates into a depth interval for each of the two models used in our experiments, Metric3Dv2 and UniDepthV2.

\begin{figure*}[tp]
  \centering
  \includegraphics[width=\linewidth]{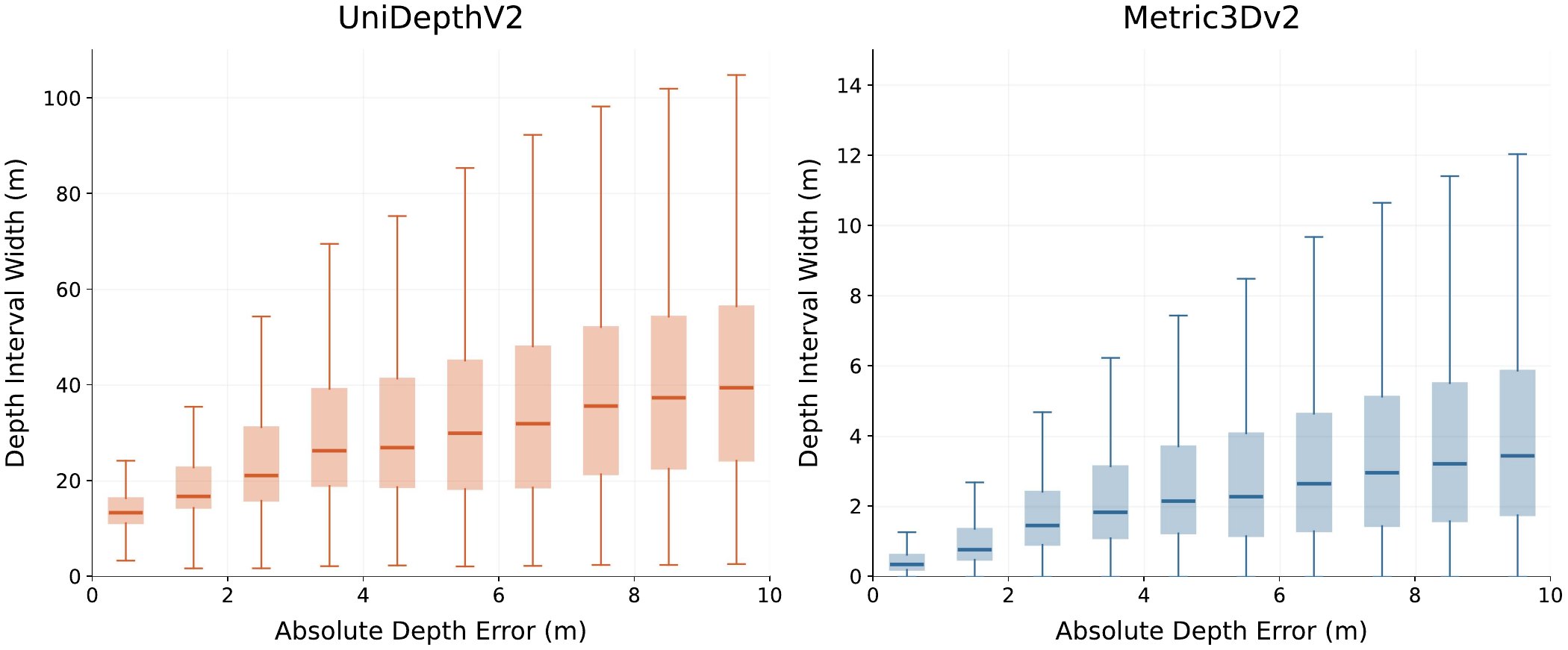}
  \caption{\textbf{Absolute depth error and interval width across depth models.}
Depth interval width distributions for UniDepthV2 (left) and Metric3Dv2 (right) in 1\,m bins of absolute depth error on KITTI training images.
Boxes span the 25th--75th percentiles, with medians marked by horizontal lines.
Whiskers extend to the most extreme values within 1.5 times the interquartile range from the box edges.}
  \label{fig:supp-depth-interval-models}
\end{figure*}

\subsection{Metric3Dv2}
\label{sec:supp-metric3dv2-interval}
Metric3Dv2~\cite{metric3dv2} trains confidence using relative depth error $e=|d-z^*|/z^*$ against ground-truth depth $z^*$, minimizing
\begin{equation}
  \ell_{\rm conf}(c,d,z^*)=\left|c-(1-e)\right|
\end{equation}
over valid pixels with $e<1$.
Thus, $c$ estimates $1-e$, with values closer to 1 indicating smaller error.
For confidence $c>0$, the output transformation and error measure are
\begin{equation}
  g(c)=1-c,\qquad E(r)=\frac{|d-rd|}{rd}=\left|\frac{1}{r}-1\right|
\end{equation}
The resulting tolerance $u=\max(0,1-c)$ satisfies $0\leq u<1$.
The allowed scale factors satisfy
\begin{equation}
  \left|\frac{1}{r}-1\right|\leq u
  \quad\Longleftrightarrow\quad
  \frac{1}{1+u}\leq r\leq\frac{1}{1-u}
\end{equation}
The two bounds give the relative tolerances
\begin{equation}
  \delta^-(u)=\frac{u}{1+u},
  \qquad
  \delta^+(u)=\frac{u}{1-u}
\end{equation}
Substituting them into the interval construction yields
\begin{equation}
  \begin{aligned}
    d^-(d,u)&=\max\!\left(\epsilon,\frac{d}{1+u}\right),\\
    d^+(d,u)&=\max\!\left(\epsilon,\frac{d}{1-u}\right)
  \end{aligned}
\end{equation}
When $c\geq1$, $u=0$ and the two depth bounds coincide.
As $c$ decreases below 1, both relative tolerances increase, with the upper tolerance exceeding the lower one.

\begin{table*}[tp]
  \centering
  \caption{\textbf{Odometry estimation on the KITTI Odometry Dataset.}
Metric evaluation preserves the estimated scale, whereas scale-aligned evaluation adjusts it to match ground truth.
Lower is better for all metrics.
Our method achieves competitive odometry performance across different depth models.}
  \label{tab:supp-kitti-odometry}
  \colorlet{kittiBaselineText}{black!55}
  \newcommand{\kittiBaselineRow}[7]{\textcolor{kittiBaselineText}{#1}
    & \textcolor{kittiBaselineText}{#2} & \textcolor{kittiBaselineText}{#3} & \textcolor{kittiBaselineText}{#4}
    & \textcolor{kittiBaselineText}{#5} & \textcolor{kittiBaselineText}{#6} & \textcolor{kittiBaselineText}{#7}}
  \def\kittiMetricExpRows{\kittiBaselineRow{FUMET--VADepth~\cite{fumet,va_depth}}
      {5.928}{\textbf{1.426}}{23.563} {10.486}{2.350}{23.514} \\
    \kittiBaselineRow{VADepth~\cite{va_depth}}
      {9.608}{3.001}{72.324} {13.245}{4.902}{27.468} \\
    \kittiBaselineRow{SA4Depth~\cite{li2026sa4depth}}
      {37.527}{15.742}{217.505} {35.885}{18.106}{78.956} \\
    \kittiMethodSeparator
    Ours (Metric3Dv2)
      & \textbf{5.182} & 1.823 & \textbf{14.853} & \textbf{4.432} & \textbf{1.366} & \textbf{9.992} \\
    Ours (UniDepthV2)
      & 7.490 & 2.060 & 23.640 & 15.016 & 2.414 & 33.192 \\
}
\def\kittiScaleAlignedExpRows{\kittiBaselineRow{DepthFormer~\cite{guizilini2022depthformer}}
      {5.305}{\textbf{0.890}}{22.916} {4.918}{\textbf{1.223}}{7.006} \\
    \kittiBaselineRow{ProDepth~\cite{prodepth}}
      {5.145}{1.391}{24.815} {7.563}{2.164}{10.348} \\
    \kittiBaselineRow{Monodepth2~\cite{monodepthv2}}
      {8.193}{1.758}{38.671} {8.398}{3.212}{12.377} \\
    \kittiBaselineRow{Lite-Mono~\cite{litemono}}
      {9.125}{2.028}{43.274} {8.914}{3.203}{13.318} \\
    \kittiBaselineRow{SC-Depth~\cite{scdepthv3}}
      {8.988}{3.074}{31.297} {10.460}{3.730}{14.108} \\
    \kittiBaselineRow{ManyDepth~\cite{manydepth}}
      {13.375}{2.940}{61.959} {10.180}{4.260}{16.417} \\
    \kittiMethodSeparator
    Ours (Metric3Dv2)
      & \textbf{4.338} & 1.823 & \textbf{13.523} & \textbf{2.936} & 1.366 & \textbf{4.697} \\
    Ours (UniDepthV2)
      & 5.253 & 2.060 & 16.825 & 7.596 & 2.414 & 12.653 \\
}

  \small
  \setlength{\tabcolsep}{3pt}
  \renewcommand{\arraystretch}{1.1}
  \def\kittiMethodSeparator{}
  \begin{tabular*}{\textwidth}{@{\extracolsep{\fill}}lcccccc@{}}
    \toprule
    & \multicolumn{3}{c}{Sequence 09} & \multicolumn{3}{c}{Sequence 10} \\
    \cmidrule(lr){2-4}\cmidrule(lr){5-7}
    Method & $t_{\rm err}$ (\%) & $r_{\rm err}$ ($^\circ$/100\,m) & ATE (m)
         & $t_{\rm err}$ (\%) & $r_{\rm err}$ ($^\circ$/100\,m) & ATE (m) \\
    \midrule
    \multicolumn{7}{@{}l}{\textit{Metric}} \\
    \kittiMetricExpRows
    \midrule
    \multicolumn{7}{@{}l}{\textit{Scale-aligned}} \\
    \kittiScaleAlignedExpRows
    \bottomrule
  \end{tabular*}
\end{table*}

\begin{figure*}[tp]
  \centering
  \includegraphics[width=0.90\linewidth]{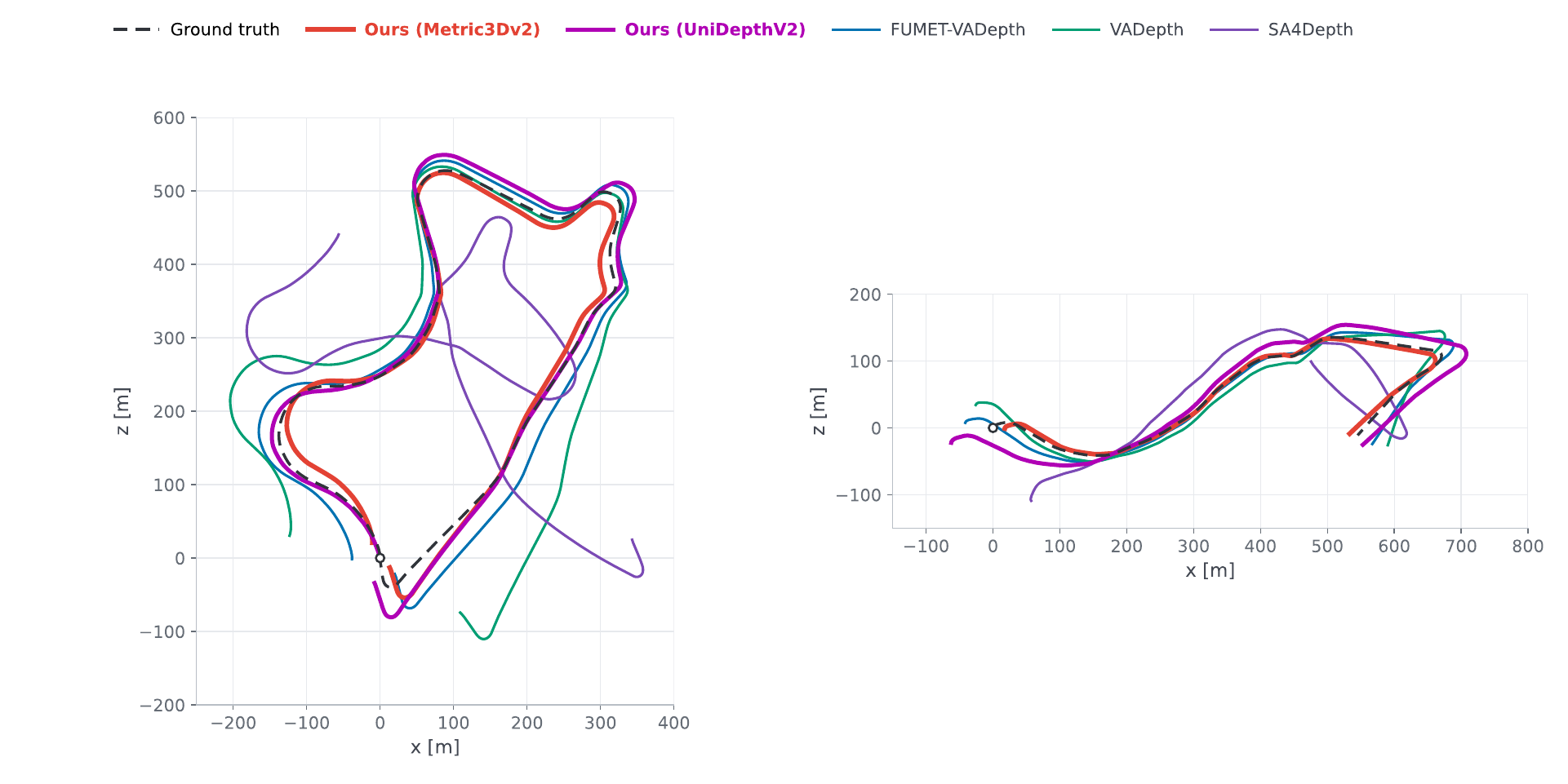}
  \caption{\textbf{Metric odometry trajectories on KITTI.}
Ground-truth and estimated trajectories for Sequence 09 (left) and Sequence 10 (right).
The estimated metric scale is preserved without rescaling.}
  \label{fig:kitti-odom2-trajectories}
\end{figure*}

\begin{figure*}[tp]
  \centering
  \includegraphics[width=0.90\linewidth]{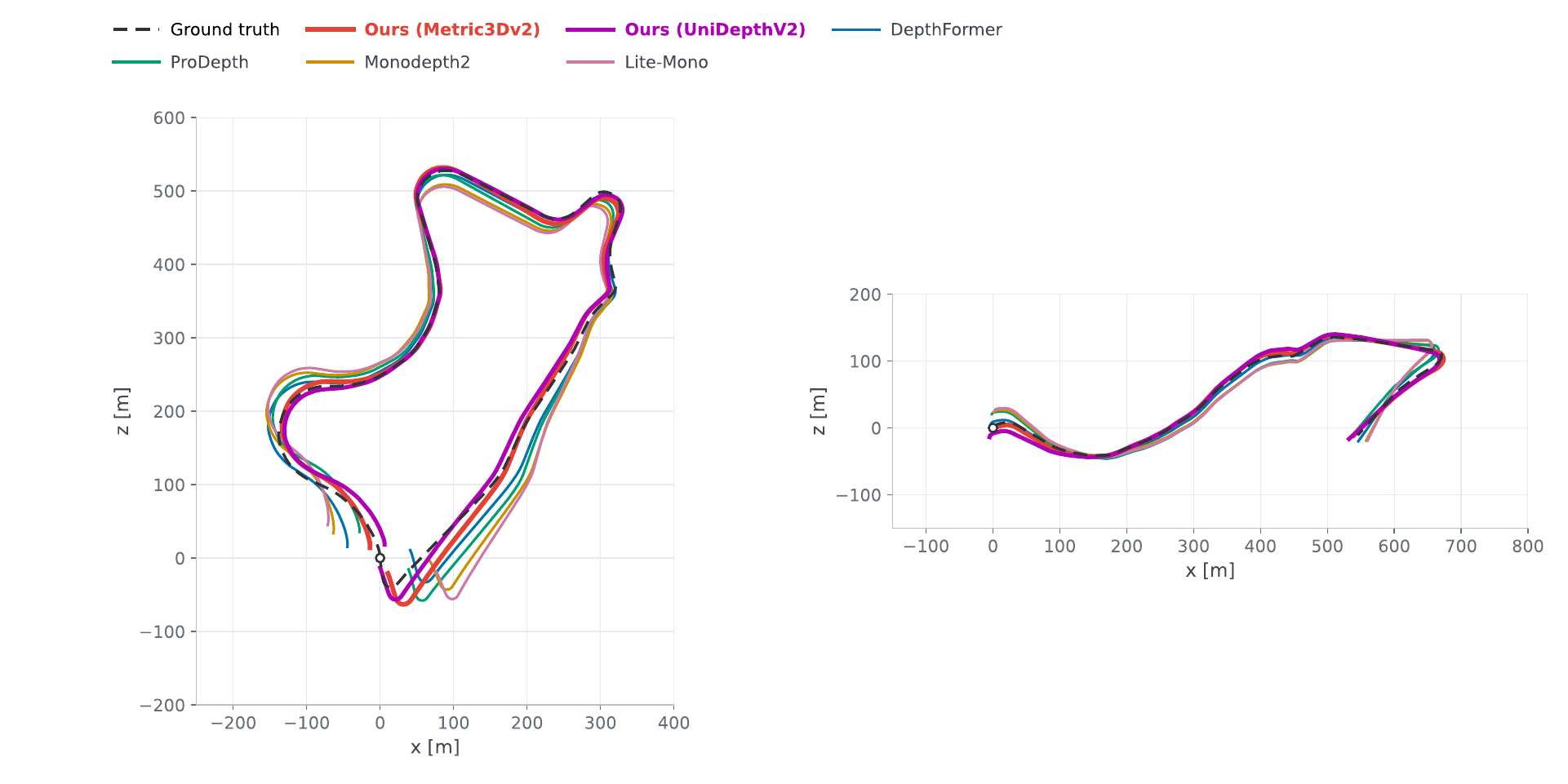}
  \caption{\textbf{Scale-aligned odometry trajectories on KITTI.}
Ground-truth and estimated trajectories for Sequence 09 (left) and Sequence 10 (right) after alignment including scale.}
  \label{fig:kitti-odom-trajectories}
\end{figure*}

\subsection{UniDepthV2}
\label{sec:supp-unidepthv2-interval}
UniDepthV2~\cite{unidepthv2} trains its confidence predictor to output a per-pixel estimate $c\geq0$ of the absolute log-depth error $|\log z^*-\log d|$.
The corresponding output transformation and error measure are
\begin{equation}
  g(c)=c,\qquad E(r)=|\log(rd)-\log d|=|\log r|
\end{equation}
The error tolerance is $u=\max(0,c)=c$, and the allowed scale factors satisfy
\begin{equation}
  |\log r|\leq u
  \quad\Longleftrightarrow\quad
  \exp(-u)\leq r\leq \exp(u)
\end{equation}
These bounds give the relative tolerances
\begin{equation}
  \delta^-(u)=1-\exp(-u),
  \qquad
  \delta^+(u)=\exp(u)-1.
\end{equation}
Substituting $1-\delta^-(u)=\exp(-u)$ and $1+\delta^+(u)=\exp(u)$ into Eq.~\eqref{eq:supp-depth-interval} gives the interval endpoints
\begin{equation}
  \begin{aligned}
    d^-(d,u)&=\max\!\left(\epsilon,d\exp(-u)\right),\\
    d^+(d,u)&=\max\!\left(\epsilon,d\exp(u)\right)
  \end{aligned}
\end{equation}

\section{Depth Interval Analysis Across Models}
\label{sec:supp-depth-interval-models}
To show that our method is effective across depth models, we report a depth interval analysis for both Metric3Dv2~\cite{metric3dv2} and UniDepthV2~\cite{unidepthv2}.
Using 25,516 KITTI training images with sparse LiDAR reference depth $z_{\rm gt}$, we measure absolute depth error $|z_{\rm gt}-d|$ and interval width $d^+-d^-$ in meters.

Figure~\ref{fig:supp-depth-interval-models} shows that the median interval width increases with absolute depth error for both models.
These results show that our method effectively adapts depth tolerances to prediction error across different models.

\section{Experimental Results on KITTI}
\label{sec:supp-kitti}
Figures~\ref{fig:kitti-odom2-trajectories} and~\ref{fig:kitti-odom-trajectories} compare estimated and ground-truth trajectories on Sequences 09 and 10 of the KITTI Odometry Dataset~\cite{kitti} in the metric and scale-aligned settings, respectively.
Table~\ref{tab:supp-kitti-odometry} reports the corresponding odometry errors.
With UniDepthV2 in place of Metric3Dv2, our method remains competitive with the baselines.
These odometry results demonstrate that our method is effective across different depth models.

\end{document}